\documentclass[letterpaper, 10 pt, conference]{ieeeconf}

\IEEEoverridecommandlockouts
\usepackage{amsmath,amssymb,amsfonts}
\usepackage{bm}

\usepackage{graphicx}
\usepackage{booktabs}
\usepackage{multirow}
\usepackage{array}
\usepackage{capt-of}

\usepackage{algorithm}
\usepackage{algpseudocode}

\usepackage{cite}
\usepackage{url}
\usepackage{xcolor}
\usepackage{microtype}
\usepackage[colorlinks=true,linkcolor=blue,citecolor=blue,urlcolor=blue]{hyperref}

\graphicspath{{./Figures/}}

\makeatletter
\g@addto@macro\normalsize{%
  \setlength{\abovedisplayskip}{7pt plus 2pt minus 2pt}%
  \setlength{\belowdisplayskip}{7pt plus 2pt minus 2pt}%
  \setlength{\abovedisplayshortskip}{0pt plus 1pt}%
  \setlength{\belowdisplayshortskip}{6pt plus 2pt minus 2pt}}
\let\@figmakecaption\@makecaption
\long\def\@makecaption#1#2{%
  \ifx\@captype\@IEEEtablestring
    {\centering\footnotesize #1\\\scshape #2\par}\vskip 5pt\relax
  \else
    \@figmakecaption{#1}{#2}%
  \fi}
\def\bstctlcite#1{\immediate\write\@auxout{\string\citation{#1}}}
\makeatother

\title{\LARGE \bf
POINSOT: A Five-Point View of\\Simulation-Only Training for Humanoid Loco-Manipulation
}

\newif\ifanonymous
\anonymousfalse

\ifanonymous
  \author{\phantom{}}
\else
  \author{\hspace*{-\tabcolsep}\parbox{\textwidth}{\raggedright
  \textbf{Hongming Chen}$^{1,2,*}$, \textbf{Yudong Fan}$^{1,*}$, \textbf{Qize Yu}$^{3,*}$, \textbf{Xinhang Liu}$^{1}$, \textbf{Hongxi Wang}$^{1}$, \textbf{Ziliang Li}$^{1,2}$, \textbf{Teli Ma}$^{1,4}$, \\
  \textbf{Jiangpeng Hu}$^{1}$, \textbf{Zewei Zhang}$^{1}$, \textbf{Peize Liu}$^{1,6}$, \textbf{Zhuoran Li}$^{1,7}$, \textbf{Zehui Zhao}$^{1}$, \textbf{Liang Pan}$^{1,5}$, \\
  \textbf{Heming Wang}$^{1}$, \textbf{Yuntao Ma}$^{1}$, \textbf{Qiming Zhang}$^{1,\dagger}$, \textbf{Ping Luo}$^{5,\dagger}$, \textbf{Tingxiang Fan}$^{1,\dagger}$\endgraf
  \vspace{5pt}
  {\normalsize $^{1}$Light Origins, $^{2}$Sun Yat-sen University, $^{3}$Peking University, $^{4}$HKUST (GZ), $^{5}$The University of Hong Kong,\\
  $^{6}$HKUST, $^{7}$Harbin Institute of Technology, Shenzhen.
  \\$^{*}$Equal Contribution, $^{\dagger}$Corresponding authors\\
  Project page: \url{https://xiaodao-chen.github.io/poinsot/}\endgraf}}\hspace*{-\tabcolsep}%
  }
\fi

\usepackage{flushend}

\begin{document}
\bstctlcite{BSTcontrol}

\maketitle
\thispagestyle{empty}
\pagestyle{empty}

\begin{abstract}
Climbing stairs to retrieve an object requires a humanoid to coordinate foot placement with a precise reach. Such demonstrations are difficult to collect through whole-body teleoperation, particularly when the terrain or object placement changes. We present POINSOT, a {\ifdefined\XeTeXversion\fontfamily{lmr}\selectfont\fi\mdseries Five-\textbf{POIN}t \textbf{S}imulation-\textbf{O}nly \textbf{T}raining} framework for fine-tuning humanoid vision-language-action (VLA) models entirely in simulation.
A five-point target specifies the position and heading of the pelvis, the pose of each palm, and the position of each ankle. We use this representation both to generate demonstrations and to command the robot.
We train a whole-body tracker on flat ground and stairs using a terrain-conditioned world model and a multiscale tracking reward. The tracker achieves centimeter-level hand accuracy on flat ground and traverses stairs without direct terrain observations.
To generate demonstrations, we freeze the tracker and execute each programmatically generated motion at multiple object placements. A closed-form feedback law adjusts the palm targets during execution. We pair rendered onboard views of successful rollouts with the corrected targets to fine-tune $\pi_{0.5}$.
In a controlled comparison on simulated stair trajectories, a VLA predicting five-point targets succeeds in 98.9\% of episodes, compared with 40.9\% for a VLA predicting tracker latents. The five-point interface lets the tracker update position errors between VLA predictions. On a Unitree G1, a single VLA fine-tuned in simulation climbs stairs and grasps an object at the top, picks up objects from the floor, and presses a button to open a door. We will release the code.
\end{abstract}

\par\medskip
\noindent\hfill\begin{minipage}{0.92\columnwidth}
  \ifdefined\XeTeXversion\fontfamily{lmr}\selectfont\fi
  \small\raggedright
  \textit{``\ldots\ all is abridged and simplified, as soon as we place ourselves in a right point of view.''}\par
  \vspace{3pt}
  \raggedleft\footnotesize
  ---\,Louis Poinsot, 1834\par
  \textit{Outlines of a New Theory of Rotatory Motion}~\cite{poinsot1834outlines}
\end{minipage}\par

\section{Introduction}
\label{sec:intro}
\begin{figure}[t]
  \centering
  \includegraphics[width=\columnwidth]{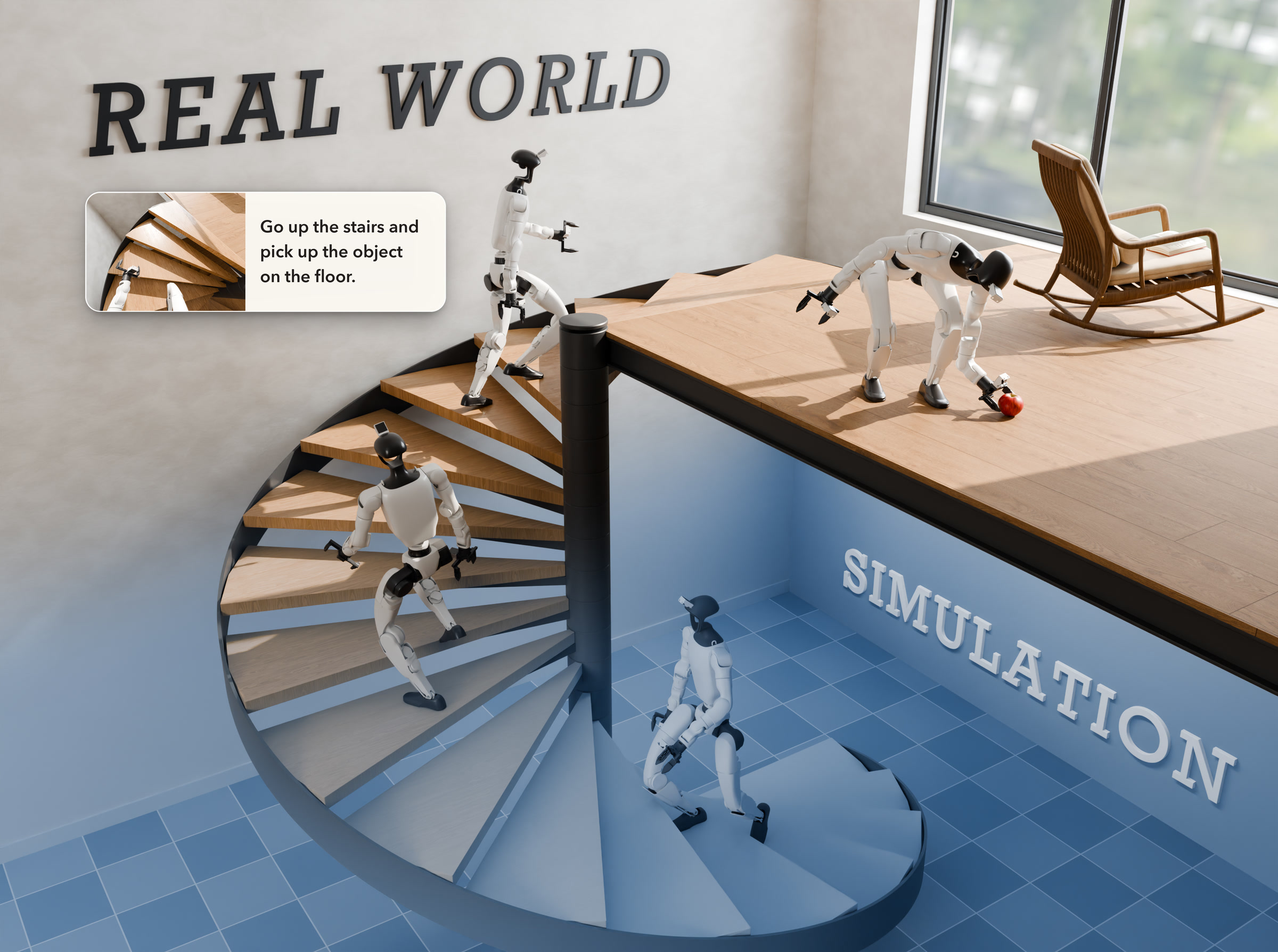}
  \caption{Illustration of the task. A humanoid climbs a spiral staircase and reaches for an object on the landing. Fig.~\ref{fig:real}(e) shows the physical experiment.}
  \label{fig:teaser}
\end{figure}

To retrieve an object from an upstairs landing (Fig.~\ref{fig:teaser}), a humanoid must place its feet on successive treads and finish the climb within reach of the object. The staircase constrains where the robot can step, while the object's location determines where it must stand to grasp it. Vision-language-action (VLA) models have learned a wide range of manipulation skills~\cite{huang2026loei,pi2025pi05}, yet real-world evaluations of humanoid VLAs have largely focused on flat ground~\cite{yang2026zerohlm,kim2026legs,wang2026vlk}.

One obstacle is collecting demonstrations that cover both terrain geometry and object placement. With whole-body teleoperation~\cite{ze2026twist2}, an operator must coordinate the robot's steps with the stairs in real time and then guide the hand to the object. Both stair climbing and reaching down to the floor can be difficult to demonstrate~\cite{wang2026humanoidarena,bushuyeu2026fiatlux}. Moving the object calls for another demonstration.

Synthesizing whole-body motions~\cite{xie2026grail,yang2026zerohlm,kim2026legs,wang2026vlk} and executing them in simulation lets us reuse a reference motion across object placements. The challenge is to adjust the reach without disturbing the planned footholds. Even at the original placement, tracking errors may leave the hand several centimeters short of the object.

Whether we can make this adjustment directly depends on the tracker's command interface. Neither latent tokens~\cite{luo2025sonic,xie2026grail,yang2026zerohlm} nor joint trajectories~\cite{wang2026vlk,li2026tango} expose a palm target that we can shift toward the object. Interfaces that specify only the pelvis or the head and hands~\cite{luo2025sonic} leave footholds unspecified. Training a separate policy for each task~\cite{wu2026sugarv2} can be slow and requires task-specific rewards.

\begin{figure*}[t]
  \centering
  \includegraphics[width=\linewidth]{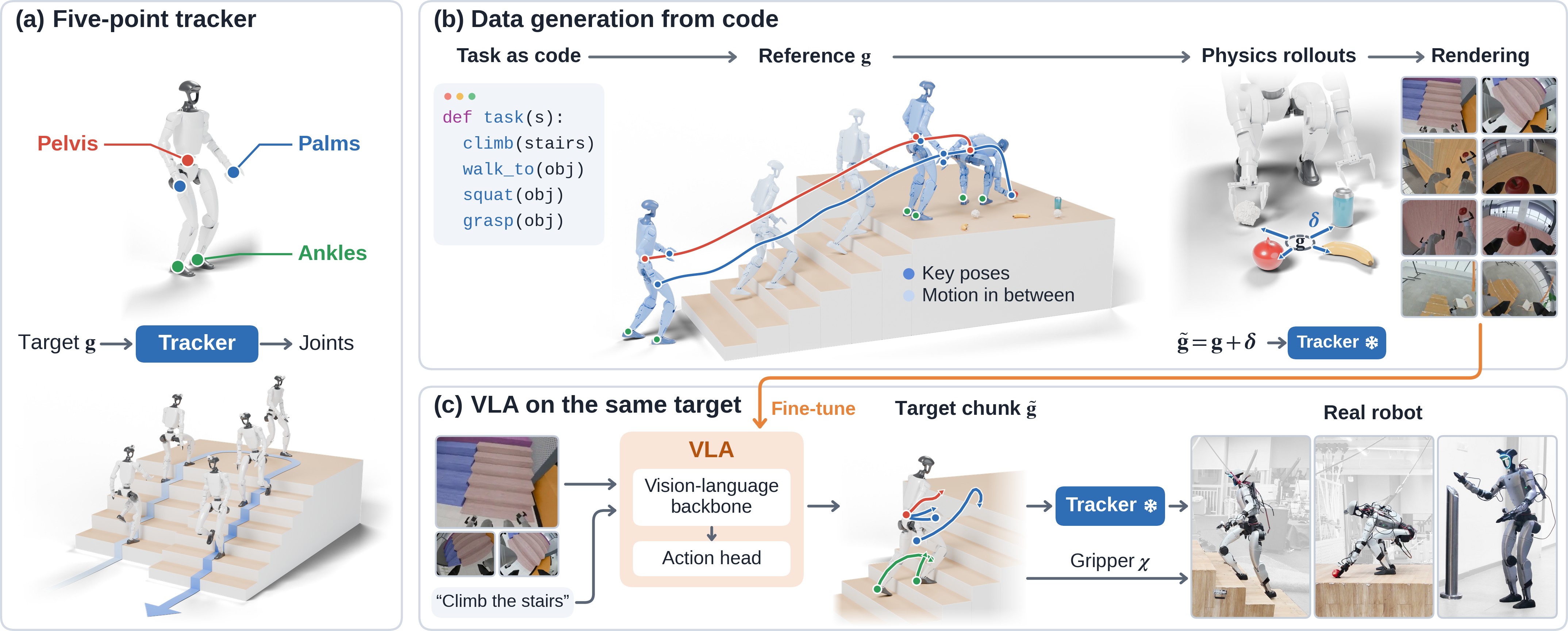}
  \caption{POINSOT overview. (a) A tracker is trained to follow five-point targets $\mathbf{g}$. (b) A task program generates a reference motion. As the frozen tracker executes it in simulation, a closed-form correction $\boldsymbol{\delta}$ adjusts the palm targets, and successful rollouts are rendered. (c) The VLA learns to predict the corrected targets $\tilde{\mathbf{g}}$ and gripper commands $\boldsymbol{\chi}$ from onboard observations and a skill instruction. The same tracker executes these targets on the robot.}
  \label{fig:pipeline}
\end{figure*}

We present POINSOT (Fig.~\ref{fig:pipeline}), a framework for a humanoid VLA entirely in simulation. We use a five-point target~\cite{hu2026workhorse,archon2026anchor1,yang2026sphlm} to specify the pelvis position and heading, both palm poses, and both ankle positions. The ankle targets specify where to step. The palm targets let us adjust the reach as the robot moves.

We train a single tracker for stair traversal and precise hand tracking, then freeze it for data generation and deployment. A motion generator~\cite{wang2026motionbricks,rempe2026kimodo} produces reference motions from task programs. As the tracker executes a reference, a closed-form feedback law adjusts the palm targets to the measured object pose while preserving the planned footholds. We pair rendered onboard views of successful rollouts with the corrected five-point targets to fine-tune $\pi_{0.5}$~\cite{pi2025pi05}.

The same representation also determines how the robot responds to deviations during execution. The VLA predicts one second of targets and gripper commands at a time and replans at 5\,Hz. 
Between predictions, the tracker compares the targets with the odometry estimate at 50\,Hz, so it can correct drift within each chunk. Predicting the tracker's latent tokens directly bypasses this comparison.

We evaluate each component in simulation and the full system on hardware. Our tracker completes 92.2\% of stair trials, compared with 50.0\% for the best baseline, Anchor~1~\cite{archon2026anchor1}. On flat ground, its mean hand position error is 1.3\,cm, compared with 2.5\,cm for the most accurate baseline, SuperMimic~\cite{liao2026supermimic} trained with stair motions. Because the correction compensates for tracking errors and the displaced object, each reference yields successful rollouts at many object placements. With the same number of rollouts, training across placements raises VLA success on all three manipulation tasks. With the same rollouts and tracker, a VLA that predicts five-point targets completes 98.9\% of stair episodes, compared with 40.9\% for one that predicts latent tokens. Finally, a VLA fine-tuned entirely in simulation transfers zero-shot to a Unitree G1 that climbs stairs and grasps an object at the top. We will release the code.

\section{Related Work}
\label{sec:related}

\noindent\textbf{Whole-body control.}
Humanoid controllers can use terrain observations to guide foot placement, as in Light-Loco-Parkour~\cite{chen2026llp}, or follow footholds specified by a reference motion~\cite{chen2025gmt,ze2026twist2,liao2026supermimic}. SONIC~\cite{luo2025sonic} encodes reference motions as latent tokens. Workhorse~\cite{hu2026workhorse} tracks five links with a separate controller for each task. General-purpose trackers such as ScaleBFM~\cite{zeng2026scalebfm} and Anchor~1~\cite{archon2026anchor1} also accept five-point targets, but struggle to traverse stairs reliably. To use one tracker throughout a climb and a subsequent grasp, we train it on both flat-ground motions and procedurally generated stair motions. We condition the world model on terrain geometry during training and use a multiscale reward for precise hand tracking. The deployed tracker receives no direct terrain observations.

\noindent\textbf{Training data for humanoid VLAs.}
Whole-body teleoperation~\cite{ze2026twist2} can depend on views unavailable to the robot's cameras~\cite{cheng2025opentelevision,messikommer2025student}. Zero-HLM synthesizes trajectories from a small set of simulated teleoperation demonstrations~\cite{yang2026zerohlm}. LEGS avoids teleoperation~\cite{kim2026legs}, and VLK synthesizes interactions in reconstructed scenes~\cite{wang2026vlk}. These systems focus on flat ground in real-world evaluations.

WOLF-VLA demonstrates stair climbing in simulation~\cite{boukheddimi2026wolfvla}. GRAIL generates interaction references from video world models and uses separate policies for climbing real stairs and picking up objects~\cite{xie2026grail}. Other systems use a language model to coordinate separate locomotion and manipulation modules~\cite{song2026mobilerua}. In POINSOT, a single VLA fine-tuned on simulated rollouts controls both stair ascent and grasping on the real robot, with an operator issuing one instruction per skill.

\noindent\textbf{Simulation-based data generation.}
Reusing a demonstration across object placements requires updating both the robot's motion and the corresponding camera images. Prior methods learn residual corrections in simulation~\cite{xiao2025pld} or online on a real humanoid~\cite{ren2026atlas}. We compute palm corrections in closed form from the simulated state. Recording the executed motion lets us render the resulting contacts from each onboard camera.

Reconstructions based on 3D Gaussian splatting~\cite{jia2025discoverse,wang2026lightnav0,kim2026legs,wang2026vlk} can produce photorealistic views, although the captured layout and lighting can be difficult to vary~\cite{lightorigins2026lightnav05}. Simulator renderers support appearance randomization~\cite{he2025viral,xue2025doorman} but require scene assets. Following work on procedural scene generation~\cite{raistrick2023infinigen,lightorigins2026lightnav05}, we use one program to define the collision geometry and the rendered scene. This lets us vary materials, lighting, and furniture placement across renderings of the same rollout.

\section{Method}
\label{sec:method}
We first define the motion targets shared by the tracker and the VLA (Section~\ref{sec:problem}). We then describe how we train the tracker (Section~\ref{sec:tracker}) and use it to turn kinematic references into demonstrations for VLA fine-tuning (Section~\ref{sec:datagen}).

\subsection{Problem Statement}
\label{sec:problem}
We specify whole-body motion with a five-point target
\begin{equation}
  \mathbf{g} = \left(\hat{\mathbf{p}}^{\mathrm{pel}},\ \hat{\psi},\ \hat{\mathbf{T}}^{\mathrm{hand}}_{l,r},\ \hat{\mathbf{p}}^{\mathrm{foot}}_{l,r}\right),
  \label{eq:five}
\end{equation}
where hats denote targets and unhatted symbols denote measurements. The pelvis target comprises a position $\hat{\mathbf{p}}^{\mathrm{pel}}\in\mathbb{R}^3$ and a heading $\hat{\psi}$. For each side $i\in\{l,r\}$, the palm target $\hat{\mathbf{T}}^{\mathrm{hand}}_i=(\hat{\mathbf{R}}^{\mathrm{hand}}_i,\hat{\mathbf{p}}^{\mathrm{hand}}_i)\in SE(3)$ specifies both orientation and position. The ankle target $\hat{\mathbf{p}}^{\mathrm{foot}}_i\in\mathbb{R}^3$ specifies position alone. Encoding heading as $(\cos\hat{\psi},\sin\hat{\psi})$ and each palm rotation in its continuous six-dimensional representation gives 29 components in $\mathbf{g}$.

A task program samples a scene, object placements, and a sequence of skills. Each skill has a language instruction $\ell$ and a success condition. We seek a VLA policy $\pi_\theta$ that maps the robot's observations to a one-second chunk of five-point targets and gripper commands,
\begin{equation}
  (\mathbf{g},\boldsymbol{\chi})_{t:t+49} \sim \pi_\theta\bigl(\,\cdot \mid \mathbf{I}_t,\ \mathbf{q}_t,\ \mathbf{n}_t,\ \ell\bigr),
  \label{eq:problem}
\end{equation}
where $t$ is the replanning step. The commands $\boldsymbol{\chi}\in[0,1]^{2}$ specify the two gripper closures. The policy conditions on the current instruction, head and wrist camera images $\mathbf{I}_t$, joint positions $\mathbf{q}_t\in\mathbb{R}^{29}$, and the gravity direction $\mathbf{n}_t\in\mathbb{R}^{3}$ in the pelvis frame. The frozen tracker uses odometry to estimate the pelvis pose during execution. All fine-tuning data for $\pi_\theta$ are generated in simulation.

We assume that objects remain stationary until the robot moves them. The policy receives one skill instruction at a time.

The five-point target describes the desired motion independently of the joint actions needed to execute it. In principle, a different tracker could use the same labels. During execution, the encoder compares the targets with the measured robot state at every control step. A VLA that predicts the encoder output directly bypasses this comparison. We evaluate both interfaces in Section~\ref{sec:exp_ablation}.

\subsection{Five-Point Whole-Body Tracker}
\label{sec:tracker}
\begin{figure}[t]
  \centering
  \includegraphics[width=\columnwidth]{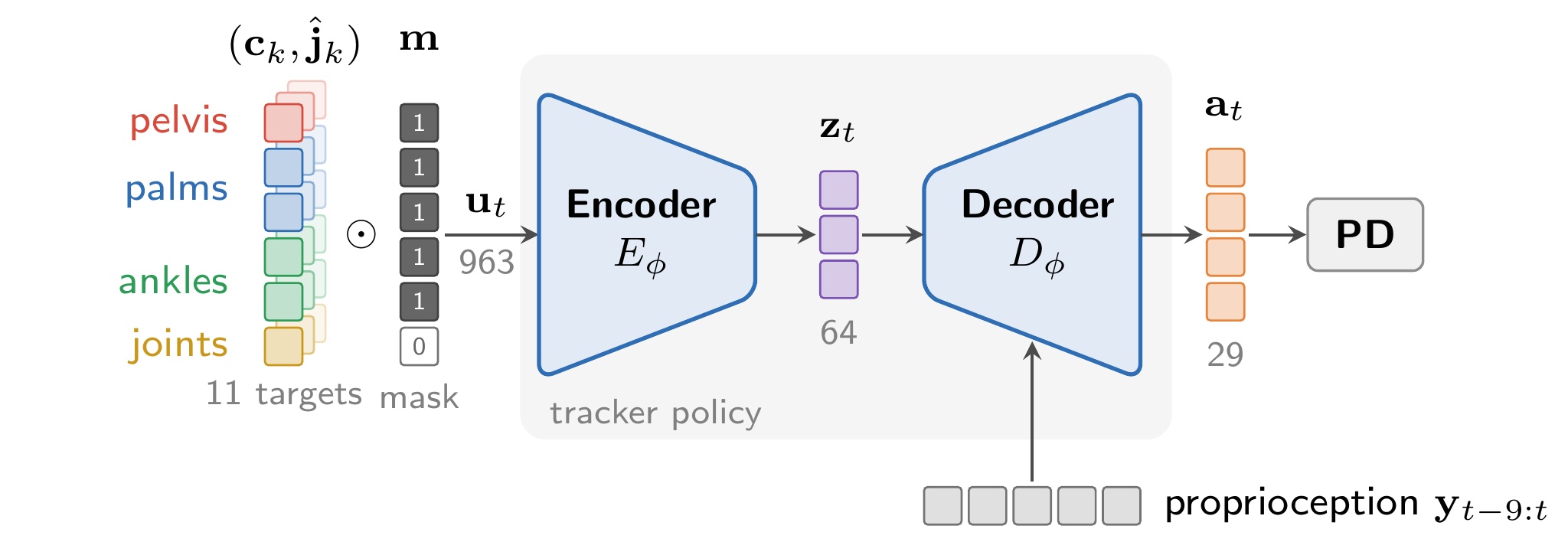}
  \caption{Tracker architecture in five-point mode. The mask $\mathbf{m}$ zeroes the joint references, and the decoder also receives proprioception $\mathbf{y}_{t-9:t}$.}
  \label{fig:tracker}
\end{figure}
The tracker maps a sequence of motion targets to joint actions. We build on the model-based reinforcement learning algorithm of SuperMimic~\cite{liao2026supermimic} and train the tracker once. Its weights remain fixed during demonstration generation and VLA execution.

\subsubsection{Command representation}
\begin{table}[t]
  \caption{Command blocks and mask entries for target $k$.}
  \label{tab:cmd}
  \centering
  \setlength{\tabcolsep}{3pt}
  \resizebox{\columnwidth}{!}{%
  \begin{tabular}{llcc}
    \toprule
    Block & Content & Dim. & Five-point / joint \\
    \midrule
    Pelvis & $\mathbf{R}_{\psi}^{\top}(\hat{\mathbf{p}}^{\mathrm{pel}}_{k}-\mathbf{p}^{\mathrm{pel}})$,\ $\cos\Delta\psi_k,\ \sin\Delta\psi_k$ & 5 & 1 / 1 \\
    Palms & $\mathbf{R}_{\psi}^{\top}(\hat{\mathbf{p}}^{\mathrm{hand}}_{i,k}-\mathbf{p}^{\mathrm{hand}}_{i})$,\ $\mathrm{rot6}(\mathbf{R}^{\mathrm{hand}\top}_{i}\hat{\mathbf{R}}^{\mathrm{hand}}_{i,k})$ & $2\times9$ & 1 / 0 \\
    Ankles & $\mathbf{R}_{\psi}^{\top}(\hat{\mathbf{p}}^{\mathrm{foot}}_{i,k}-\mathbf{p}^{\mathrm{foot}}_{i})$ & $2\times3$ & 1 / 0 \\
    Joints & $\hat{\mathbf{q}}_{k}$,\ $0.1\,\dot{\hat{\mathbf{q}}}_{k}$ & 58 & 0 / 1 \\
    \bottomrule
  \end{tabular}}
\end{table}
At each control step (50\,Hz), the tracker receives 11 targets spanning 0.4\,s, spaced 0.04\,s apart. Table~\ref{tab:cmd} lists the command blocks for target $k\in\{0,\ldots,10\}$. We estimate the pelvis pose from odometry and compute the palm and ankle poses by forward kinematics. We express position errors in the robot's heading frame using $\mathbf{R}_{\psi}^{\top}$, where $\mathbf{R}_{\psi}$ rotates about the vertical axis by the measured heading $\psi$. The heading error is $\Delta\psi_k=\hat{\psi}_k-\psi$. Retaining the vertical pelvis error lets the tracker follow changes in height during stepping and squatting.

For each side $i$, $\mathrm{rot6}(\cdot)$ returns the first two columns of the relative palm rotation. The joint block contains reference positions $\hat{\mathbf{q}}_k$ and scaled velocities $0.1\,\dot{\hat{\mathbf{q}}}_k$. We combine the five-point block $\mathbf{c}_k\in\mathbb{R}^{29}$ and joint block $\hat{\mathbf{j}}_k\in\mathbb{R}^{58}$ across all targets to form the encoder input
\begin{equation}
  \mathbf{u}_t = \bigl[\,\bigl(\mathbf{m}\odot(\mathbf{c}_k,\hat{\mathbf{j}}_k)\bigr)_{k=0}^{10},\ \mathbf{m}\,\bigr]\in\mathbb{R}^{963},
  \label{eq:cmd}
\end{equation}
where $\mathbf{m}\in\{0,1\}^{6}$ selects the active blocks for the pelvis, the two palms, the two ankles, and the joints. The operator $\odot$ multiplies each block by its mask entry. For each training episode, we sample the five-point mode, $\mathbf{m}=(1,1,1,1,1,0)$, or the joint mode, $\mathbf{m}=(1,0,0,0,0,1)$, with equal probability. A single encoder serves both modes, whereas SuperMimic trains a separate encoder for each goal interface. We generate all VLA demonstrations in five-point mode.

\subsubsection{Network architecture}
The policy consists of an encoder and a decoder (Fig.~\ref{fig:tracker}),
\begin{align}
  \mathbf{z}_t &= E_{\phi}(\mathbf{u}_t), \label{eq:latent}\\
  \mathbf{a}_t &= D_{\phi}\bigl(\mathbf{z}_t,\ \mathbf{y}_{t-9:t}\bigr), \label{eq:policy}
\end{align}
where $\phi$ denotes the weights of two multilayer perceptrons. The encoder uses a $\tanh$ output layer to bound the latent token $\mathbf{z}_t\in[-1,1]^{64}$. The decoder outputs $\mathbf{a}_t\in\mathbb{R}^{29}$ given the latent token and $\mathbf{y}_{t-9:t}$, a stack of the ten most recent proprioceptive observations $\mathbf{y}_t=(\mathbf{q}_t,\dot{\mathbf{q}}_t,\boldsymbol{\omega}_t,\mathbf{n}_t,\mathbf{a}_{t-1})$, with joint velocities $\dot{\mathbf{q}}_t$ and pelvis angular velocity $\boldsymbol{\omega}_t$. The action defines the PD joint targets $\mathbf{q}^{\star}_t=\bar{\mathbf{q}}+\mathrm{diag}(\boldsymbol{\alpha})\,\mathbf{a}_t$, where $\bar{\mathbf{q}}$ is the default pose and $\boldsymbol{\alpha}\in\mathbb{R}^{29}$ contains per-joint scales. Neither network receives a height map or an image.

\subsubsection{Training}
We combine retargeted human motions with stair, kneeling, and squatting references from the task programs in Section~\ref{sec:datagen}. We simulate each stair reference with its corresponding staircase. Following SuperMimic, we fit a world model $\mathbf{s}_{t+1}=f_{\eta}(\mathbf{s}_t,\mathbf{a}_t,\boldsymbol{\xi})$ to simulated transitions and optimize the policy by backpropagation through imagined rollouts,
\begin{equation}
  J(\phi) = \mathbb{E}\Bigl[\,\sum_{t=0}^{H-1}\gamma^{t}\beta_t\,r_{t+1} + \gamma^{H}\beta_H\,V_{\nu}(\mathbf{s}_H)\Bigr],
  \label{eq:bptt}
\end{equation}
where $\mathbf{s}_t$ is the robot state, $\boldsymbol{\xi}$ the randomized physical parameters, $H$ the imagination horizon, $\gamma$ the discount factor, $r_{t+1}$ the reward, $\beta_t$ the survival probability, and $V_{\nu}$ a critic. We evaluate forward kinematics, rewards, and termination analytically on the predicted states. This lets us backpropagate tracking errors through the world model to the policy. We adapt this training procedure to three features of loco-manipulation.

\emph{Hand precision.} The Gaussian tracking rewards in SuperMimic become less sensitive as the tracking error approaches zero. For grasping, even a small residual error can leave a finger outside the desired contact region. We add a reward that combines exponential kernels at several scales,
\begin{equation}
  r^{\mathrm{five}}_t = \sum_{b} w_b\,\kappa_{L_b}(e_b), \qquad
  \kappa_{L}(e)=\frac{1}{|L|}\sum_{\zeta\in L}\exp(-e/\zeta),
  \label{eq:reward_five}
\end{equation}
where $b$ ranges over the positions of the pelvis, palms, and ankles and the orientations of the palms, $e_b$ is the error between the current target and the measured value, $w_b$ is a weight, and $L_b$ is a set of error scales $\zeta$. For a nonnegative scalar error $e$, the right derivative of $\exp(-e/\zeta)$ at zero is $-1/\zeta$. Scales comparable to small palm errors retain sensitivity near the grasp, while larger scales provide a learning signal farther from the target.

\emph{Terrain-dependent dynamics.} On stairs, the same robot state and action can lead to different contacts depending on the height and location of the next tread. Since $\mathbf{s}_t$ does not contain this geometry, we condition the world model on a local height scan,
\begin{equation}
  \mathbf{h}_t = \bigl[\mathcal{M}\bigl(\mathbf{p}^{\mathrm{pel}}_t + \mathbf{R}_{\psi}\mathbf{o}\bigr) - p^{\mathrm{pel}}_{z,t}\bigr]_{\mathbf{o}\in\mathcal{O}},
  \label{eq:scan}
\end{equation}
where $\mathcal{M}(\cdot)$ is the height map of the staircase, $\mathcal{O}$ a grid of horizontal offsets $\mathbf{o}$ around the pelvis, and $p^{\mathrm{pel}}_{z,t}$ the pelvis height. The world model then predicts $\mathbf{s}_{t+1}=f_{\eta}(\mathbf{s}_t,\mathbf{a}_t,\boldsymbol{\xi},\mathbf{h}_t)$. We recompute the scan at each imagined step from the predicted pelvis pose. The staircase height map is piecewise constant, so its horizontal derivative vanishes away from tread edges. Subtracting the pelvis height preserves the dependence on vertical motion.

The world model and critic use the scan during training. The deployed tracker receives no scan. Instead, the ankle targets specify footholds on the treads. At deployment, the VLA predicts these targets from observations that include camera images of the stairs.

\emph{Odometry errors.} The tracker computes its commands from an estimated pelvis pose. To simulate errors in this estimate, we add a random walk, white noise, and brief excursions to the pelvis position. We perturb heading with a bias sampled once per episode and slowly varying noise. Only the command uses the perturbed pose. The world model, reward, and critic retain the true pose.

\subsection{Simulated Demonstrations for VLA Fine-Tuning}
\label{sec:datagen}
\subsubsection{Reference generation}
\label{sec:harness}
Each demonstration begins with a reference motion for a specific scene. The reference includes the object trajectory, gripper commands, and a language instruction for each frame. Following Code as Policies~\cite{liang2023code}, we write a program for each task class, including stair ascent and descent, grasping, door opening, box carrying, and litter pickup. The program samples the scene, grasping hand, gripper pitch, and skill durations, then calls a sequence of skills. Each skill carries one instruction and ends in a key pose. For skill $j$, we solve for this pose by inverse kinematics,
\begin{equation}
  \bigl(\mathbf{q}^{\mathrm{key}}_j,\ \mathcal{S}_j\bigr) = \mathcal{K}_j\bigl(\mathcal{E},\ \mathcal{S}_{j-1}\bigr),
  \label{eq:skill}
\end{equation}
where $\mathcal{K}_j$ maps the scene geometry $\mathcal{E}$ and preceding stance $\mathcal{S}_{j-1}$ to a whole-body key pose $\mathbf{q}^{\mathrm{key}}_j$ and a new stance $\mathcal{S}_j$. The scene specifies the object position, yaw, and size, the button contact point and normal, and the terrain height map. The stance records the planted feet, pelvis pose, and any object in the gripper. Table~\ref{tab:skills} lists the inputs and key poses for individual skills.

We reject a key pose if the hand cannot reach its target, the open gripper penetrates the legs or the floor, or the center of mass leaves the support polygon. The walking skill plans the footholds and the pelvis path and adds a key pose at every foot strike. MotionBricks~\cite{wang2026motionbricks} then generates the motion between consecutive key poses, conditioned on the last frames of the preceding motion.

To avoid discontinuities at skill boundaries, we process all skills as a single clip. We fix the support feet at their footholds, plan minimum-jerk swing trajectories that clear step edges, and use arm inverse kinematics to maintain each hand's contact path. We retain clips that pass kinematic checks on penetration, foot support, foot sliding, and the end pose. We label each frame of an accepted clip with the instruction for the active skill.

\begin{table}[t]
  \caption{Inputs and key poses for each skill in the task programs.}
  \label{tab:skills}
  \centering
  \setlength{\tabcolsep}{3pt}
  \footnotesize
  \begin{tabular}{p{0.17\columnwidth}p{0.36\columnwidth}p{0.39\columnwidth}}
    \toprule
    Skill & Inputs & Key pose \\
    \midrule
    Walk to & object or button position; sampled distance and bearing to it; terrain & feet on the planned footholds, one per tread on stairs \\
    Squat & stance; pelvis height of the next reach & feet flat; least forward lean with the center of mass over the feet \\
    Reach to grasp & object position, yaw, and size; its distance and bearing from the feet & jaw center on the object center; least lean at which the arm reaches it \\
    Close gripper & held pose & unchanged; gripper closes \\
    Stand up & object in the gripper & standing with the object held \\
    Press button & contact point and normal of the button & fingertip on the contact point, aligned with the normal \\
    \bottomrule
  \end{tabular}
\end{table}

\subsubsection{Object-placement augmentation}
\label{sec:rollout}
A single reference ties the reach to one object placement. A VLA trained on that placement alone may learn to replay the reach even when the object moves. To vary the placement without regenerating the entire motion, we execute each reference several times, randomly translating the object and rotating it about the vertical axis.

Even if the object only translates, shifting the hand trajectory by the same amount can fail for two reasons. The hand may lag its target by several centimeters, and a finger may push the object away before the gripper closes. We therefore correct the target as the tracker executes the reference in simulation, using the measured wrist and object poses at each control step.

Because the palm and ankle targets are separate, we can adjust the reach while keeping the planned ankle targets. For the grasping hand, we apply a translation $\boldsymbol{\delta}_t$ and a rotation $\Delta\mathbf{R}_t$ to the palm target,
\begin{equation}
  \tilde{\mathbf{p}}^{\mathrm{hand}}_t = \hat{\mathbf{p}}^{\mathrm{hand}}_t + \boldsymbol{\delta}_t, \qquad
  \tilde{\mathbf{R}}^{\mathrm{hand}}_t = \Delta\mathbf{R}_t\,\hat{\mathbf{R}}^{\mathrm{hand}}_t ,
  \label{eq:residual}
\end{equation}
where hats denote the original targets and tildes denote the corrected targets. We omit the hand index. During the reach, we blend the reference grasp into a feasible grasp expressed in the measured object frame,
\begin{equation}
\begin{aligned}
  \boldsymbol{\delta}_t &= w_t\bigl(\mathbf{x}^{\mathrm{obj}}_t + \mathbf{R}^{\mathrm{obj}}_t\boldsymbol{\rho}_{\mu^\star} - \hat{\mathbf{p}}^{\mathrm{hand}}_{t_g} - b_t\,\mathbf{v}_t\bigr),\\
  \Delta\mathbf{R}^{\mathrm{g}}_t &= \exp\bigl(w_t \log\bigl(\mathbf{R}^{\mathrm{obj}}_t\mathbf{Q}_{\mu^\star}\,\hat{\mathbf{R}}^{\mathrm{hand}\,\top}_{t_g}\bigr)\bigr),
\end{aligned}
  \label{eq:grasp}
\end{equation}
where $\mathbf{x}^{\mathrm{obj}}_t$ and $\mathbf{R}^{\mathrm{obj}}_t$ are the measured object center and yaw rotation. Each precomputed grasp $\mu$ specifies a wrist offset $\boldsymbol{\rho}_\mu$ and orientation $\mathbf{Q}_\mu$ in the object frame. We select the grasp $\mu^\star$ closest to the reference hand pose at the nominal grasp time $t_g$. The weight $w_t\in[0,1]$ blends in the positional offset and interpolates the rotation along a geodesic. The standoff $b_t$ moves the target back along the finger axis $\mathbf{v}_t$ so that the object can enter the jaws from the front. We schedule the blend and approach separately,
\begin{equation}
\begin{gathered}
  \sigma(x)=
  \begin{cases}
    0, & x\le 0,\\
    3x^2-2x^3, & 0<x<1,\\
    1, & x\ge 1,
  \end{cases}\\
  w_t = \sigma\Bigl(\frac{t-t_g+T_w}{T_w}\Bigr),\quad
  b_t = \bar{b}\Bigl(1-\sigma\Bigl(\frac{t-t_g+T_s}{T_s}\Bigr)\Bigr),
\end{gathered}
  \label{eq:schedule}
\end{equation}
where $\sigma$ is a cubic smoothstep. We introduce the grasp correction over $T_w$ and reduce the standoff from $\bar b$ to zero over $T_s$. Both schedules end at $t_g$ with zero slope. To allow for tracking lag, we delay gripper closure until $t_g+T_c$.

The discrete grasp set and residual tracking errors can still leave the jaws slightly misaligned. We therefore rotate the finger axis toward the object as seen from the measured wrist,
\begin{equation}
  \Delta\mathbf{R}_t = \exp\bigl(w_t\min(\theta_t,\bar{\theta})\,[\mathbf{k}_t]_\times\bigr)\,\Delta\mathbf{R}^{\mathrm{g}}_t,
  \label{eq:aim}
\end{equation}
where $\theta_t$ is the angle between the finger axis in Eq.~\eqref{eq:grasp} and the direction from the measured wrist to $\mathbf{x}^{\mathrm{obj}}_t$, $\mathbf{k}_t$ is the unit axis of the rotation between them, $[\cdot]_\times$ denotes the skew-symmetric matrix, and $\bar{\theta}$ bounds the turn. 

During placement, the object may sit off center in the gripper. We therefore use the measured displacement of the object from the bin axis to correct the palm target,
\begin{equation}
  \boldsymbol{\delta}_t = \mathrm{sat}_{\bar{\delta}}\Bigl(\lambda_P\,\mathbf{e}_t + \lambda_I\sum_{\tau\le t}\mathbf{e}_\tau\,\Delta t\Bigr),
  \label{eq:place}
\end{equation}
where $\mathbf{e}_t$ is the horizontal offset from the carried object $\mathbf{x}^{\mathrm{obj}}_t$ to the axis of the bin. The coefficients $\lambda_P$ and $\lambda_I$ are gains, and $\Delta t$ is the control period. The sum starts at the beginning of the placement reach and stops accumulating while the output saturates. The function $\mathrm{sat}_{\bar{\delta}}$ clips each component to $[-\bar{\delta},\bar{\delta}]$. The integral term compensates for the steady-state error of the tracker and the unknown offset of the object in the gripper. Unlike a correction learned over repeated attempts, this feedback law uses measurements from the current rollout alone.

\subsubsection{Rendering from code}
\label{sec:render}
\begin{figure}[t]
  \centering
  \includegraphics[width=\columnwidth]{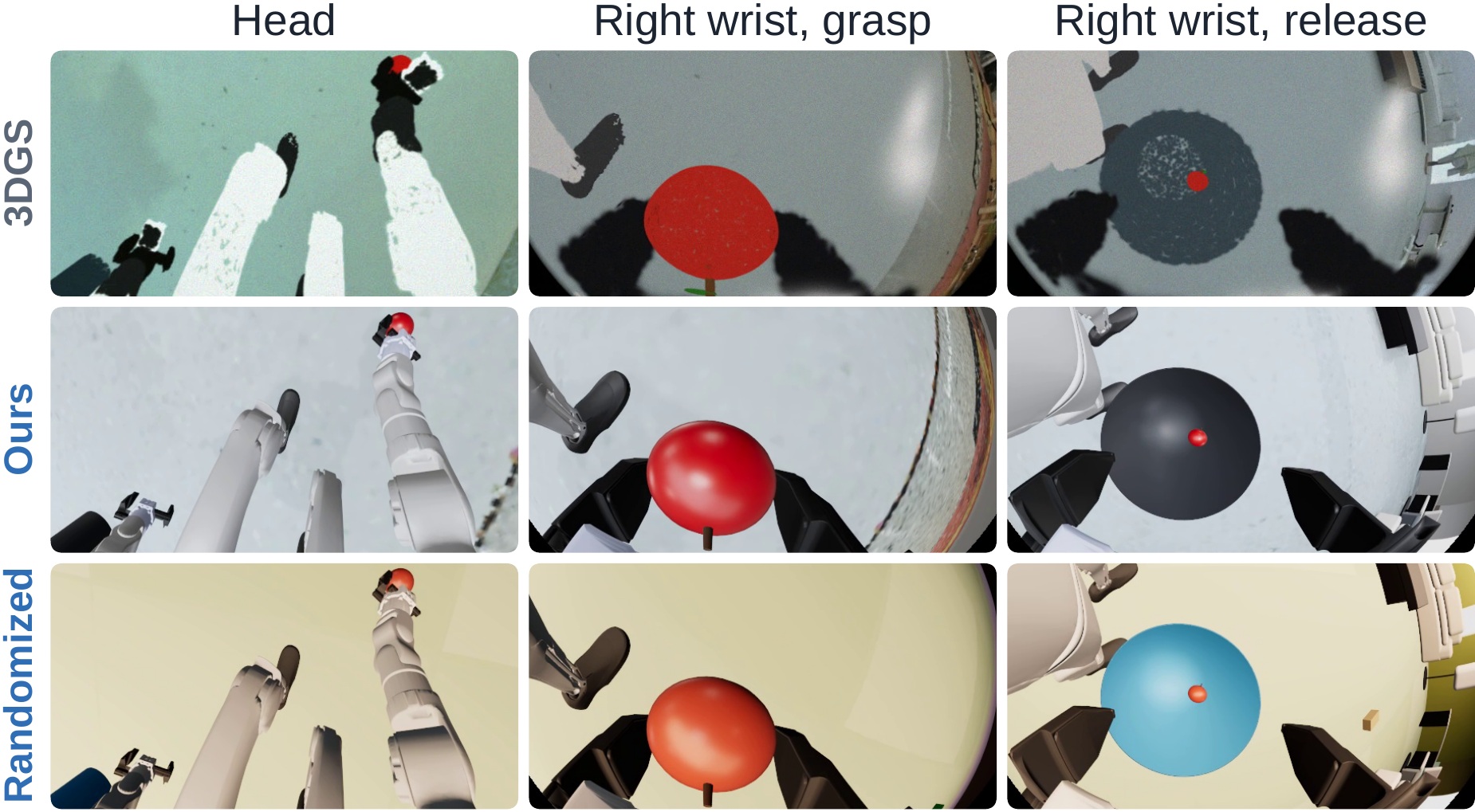}
  \caption{Three frames from the same pick-and-place rollout rendered using 3DGS (top), our renderer (middle), and our renderer with scene randomization (bottom).}
  \label{fig:render}
\end{figure}

The VLA must see the hand and object where they actually moved during execution. In our implementation of 3D Gaussian splatting (3DGS), we insert the robot and moving objects into a reconstructed background as separate Gaussians. From the onboard cameras, the arms and grippers appear as unshaded patches, and thin structures such as the bin rim are difficult to distinguish (Fig.~\ref{fig:render}, top).

We instead use the program that defines the collision geometry to construct a three.js scene with meshes, materials, and lights. We render the robot from the simulator model using the recorded joint states and place the object at its recorded pose. This preserves the relative motion of the gripper and object through grasp and release (Fig.~\ref{fig:render}, middle).

For each camera, we render a cube map and remap pixels along their viewing rays. We use a calibrated rational distortion model for the wide-angle head camera and a fisheye model for both wrist cameras. We render each rollout several times with different materials, lighting, and furniture positions (Fig.~\ref{fig:render}, bottom). For each episode, we also perturb the camera extrinsics and intrinsics, randomize image formation from gain to compression, and delay each camera by a latency measured on the robot.

\begin{table*}[t]
  \caption{Comparison with general whole-body trackers in simulation.}
  \label{tab:tracker}
  \centering
  \resizebox{\textwidth}{!}{%
  \begin{tabular}{lcccccccccc}
    \toprule
    & \multicolumn{3}{c}{Capability} & \multicolumn{3}{c}{Stair success (\%) $\uparrow$} & \multicolumn{4}{c}{Flat-ground tracking error $\downarrow$} \\
    \cmidrule(lr){2-4}\cmidrule(lr){5-7}\cmidrule(lr){8-11}
    Tracker & Sparse hand--foot targets & Global tracking & Stair training & Up & Down & All & Pelvis (cm) & Hand (cm) & Hand rot. (deg) & Ankle (cm) \\
    \midrule
    SONIC~\cite{luo2025sonic} & $\times$ & $\times$ & $\times$ & $0.0\pm0.0$ & $6.8\pm0.7$ & $3.4\pm0.4$ & $16.0\pm13.1$ & $16.0\pm13.0$ & $7.0\pm1.6$ & $15.8\pm13.0$ \\
    ScaleBFM~\cite{zeng2026scalebfm} & \checkmark & \checkmark & $\times$ & $0.0\pm0.0$ & $3.1\pm1.3$ & $1.6\pm0.6$ & $5.5\pm2.2$ & $6.0\pm2.1$ & $7.8\pm2.0$ & $5.6\pm2.3$ \\
    Anchor 1~\cite{archon2026anchor1} & \checkmark & \checkmark & \checkmark & $59.4\pm3.8$ & $40.6\pm3.8$ & $50.0\pm1.9$ & $3.4\pm2.0$ & $2.9\pm1.3$ & $3.3\pm1.3$ & $\mathbf{3.5\pm2.0}$ \\
    SuperMimic + stairs~\cite{liao2026supermimic} & \checkmark & \checkmark & \checkmark & $48.4\pm1.3$ & $29.7\pm1.3$ & $39.1\pm1.3$ & $2.4\pm1.2$ & $2.5\pm1.1$ & $1.8\pm0.8$ & $3.8\pm1.4$ \\
    Ours & \checkmark & \checkmark & \checkmark & $\mathbf{97.4\pm0.7}$ & $\mathbf{87.0\pm1.5}$ & $\mathbf{92.2\pm0.6}$ & $\mathbf{2.0\pm1.5}$ & $\mathbf{1.3\pm0.9}$ & $\mathbf{1.0\pm0.4}$ & $3.8\pm2.4$ \\
    \bottomrule
  \end{tabular}}
\end{table*}

\subsubsection{VLA fine-tuning}
For each image in a successful rollout, we pair the inputs in Eq.~\eqref{eq:problem} with the next second of corrected targets and gripper commands. We express all targets in the pelvis heading frame at the start of the chunk. The simulated object pose enters the correction law but is never an explicit input to the VLA. We fine-tune all parameters of $\pi_{0.5}$~\cite{pi2025pi05} using its flow-matching loss.

At deployment, we use the odometry estimate at the start of each chunk to transform its targets into the world frame. The tracker compares the targets in this fixed frame with the evolving robot state until the next plan takes effect.

\section{Experiments}
\label{sec:exp}
We first evaluate whether the tracker can follow hand targets precisely on flat ground and traverse stairs. We then compare two VLA action interfaces on stair trajectories and vary the frequency of position feedback. Finally, we evaluate object-placement augmentation in simulation and test whether a VLA fine-tuned entirely in simulation can perform the combined task on a Unitree G1.

\subsection{Experimental Setup}
\label{sec:setup}
We use a Unitree G1 with 29 actuated joints and two Dex1-1 parallel grippers. We evaluate all trackers in MuJoCo with hard contact, a 1\,ms physics step, and 50\,Hz control. We retain each released tracker's robot model, PD gains, and action scales and supply the same references through its native interface. SONIC~\cite{luo2025sonic} receives the joint positions and velocities because its sparse interfaces do not include the feet. ScaleBFM~\cite{zeng2026scalebfm} and Anchor~1~\cite{archon2026anchor1} receive the poses of the pelvis, hands, and feet. Our tracker receives the five-point target without terrain input. We report the better result for Anchor~1 under hard contact because its feet sink into the treads with the default soft contact settings. We also train the original SuperMimic~\cite{liao2026supermimic} with stair references added to its training set.

The stair set contains 128 clips from GRAIL~\cite{xie2026grail}, held out from our tracker training. We use eight clips for each combination of direction, riser height ($<$13, 13--16, 16--19, $\geq$19\,cm), and path (straight, turning). The flat-ground set contains 67 windows of 10\,s, 24 from LAFAN1 and 43 from in-house loco-manipulation motion capture. 

We run each clip three times, once from the initial state of the reference and twice with perturbed initial joint velocities. A run counts as a fall if the pelvis drops more than 0.35\,m below the reference or tilts more than $60^{\circ}$ from it. A stair run succeeds if the robot does not fall and, 1\,s after the clip ends, its pelvis is within 0.5\,m horizontally and 0.15\,m vertically of the final reference. For the flat-ground trials, we report world-frame errors of the pelvis, the hands (position and wrist orientation), and the ankles, averaged over all frames and both sides. Standard deviations are taken across runs for stair success and across clips for flat-ground errors.

For the VLA experiments, we fine-tune $\pi_{0.5}$ on simulated rollouts. The same rollouts could fine-tune other VLAs. The VLA replans every 0.2\,s while the tracker runs at 50\,Hz. We describe the data for each comparison below.

\subsection{Comparison with General Trackers}
\label{sec:exp_main}

Although it receives no direct terrain observations, our tracker succeeds on stairs more often than all baselines, including SuperMimic trained with stair motions (Table~\ref{tab:tracker}). It is less reliable on descents than on ascents. Neither SONIC nor ScaleBFM completes an ascent.

On flat ground, SONIC, ScaleBFM, Anchor~1, and our tracker complete all trials without falling. Our tracker has the lowest hand position and orientation errors, whereas Anchor~1 tracks the ankles slightly more closely. Because SONIC receives no global position target, pelvis drift adds to its world-frame errors.

\subsection{Position Feedback in VLA Control}
\label{sec:exp_ablation}
\emph{Action interfaces.} To compare closed-loop execution under matched training conditions, we render each of 657 stair trajectories under 24 appearances. We fine-tune two VLAs for one epoch from the same $\pi_{0.5}$ weights on the resulting 15{,}768 rendered episodes. Both use the same frozen tracker.

Both VLAs predict one-second sequences at 50\,Hz and replan at 5\,Hz. One predicts five-point targets for the pelvis, palms, and ankles. The other learns to predict the sequence of latent tokens $\mathbf{z}_t$ recorded from the encoder (Eq.~\eqref{eq:latent}) during demonstration generation. At each control step, the decoder receives the corresponding token and the latest proprioceptive history. Both policies retain a nine-step prefix from the preceding plan when replanning.

\emph{Evaluation protocol.} We evaluate both policies on the same 657 trajectories used for fine-tuning. The trajectories comprise 290 ascents, 230 descents, and 137 sequences combining both directions. We use the original scene and a recolored version with identical geometry, yielding 1{,}314 closed-loop episodes per model. This comparison measures how well each policy executes the demonstrated motions under feedback.

We apply the same success criterion to both policies. The robot must reach the end of the path before falling or timing out. We match its pelvis position to the reference to estimate progress. The pelvis must be within 0.5\,m horizontally and 0.25\,m vertically of the final reference position. We also require that progress be within five frames of the end of the last motion or that less than 0.5\,m of horizontal path remain. The time limit is 1.5 times the reference duration plus 5\,s.

\emph{Closed-loop execution.} The five-point policy succeeds in 1{,}300 of 1{,}314 episodes (98.9\%) and the latent policy in 537 (40.9\%). Of the 773 episodes in which only one policy succeeds, the five-point policy completes 768 and the latent policy completes five. Both policies succeed in 532 episodes and fail in nine.

The interfaces differ in where position feedback enters the control loop~\cite{peng2017action}. With five-point targets, the encoder recomputes tracking errors from odometry at every step (Eq.~\eqref{eq:cmd}). With predicted tokens, the decoder still receives current proprioception, but the tokens bypass this error update. The comparison changes both the prediction target and the feedback available during execution.

\emph{Position update rate.} To vary the feedback rate while keeping the action representation fixed, we use the same five-point policy on 100 distinct trajectories stratified by scene, direction, and turning, with 50 per appearance. We sample the simulated pelvis position at 5, 10, 25, or 50\,Hz without added noise or delay and hold each sample until the next update. We synchronize position updates with VLA queries so that every new plan starts from a fresh measurement. Orientation, proprioception, and control remain at 50\,Hz. At this control rate, a 5\,Hz position sample can be up to 180\,ms old when the tracker uses it. Sampling at 10\,Hz reduces the maximum age to 80\,ms without changing the VLA prediction rate.

We report the mean and standard deviation across three runs of 100 episodes per condition (Table~\ref{tab:action}). At 5\,Hz, the tracker receives a new position only when the VLA replans. One additional update between queries raises mean success from 91.7\% to 97.3\%. Increasing the rate to 50\,Hz raises it to 99.3\%. Even at 5\,Hz, the five-point policy retains a substantial advantage over the latent policy (35.0\%). These results show a benefit from updating position between queries. They do not establish how much of the difference between the two interfaces comes from access to odometry.

\begin{table}[t]
  \caption{Stair success for each VLA action and position-feedback rate.}
  \label{tab:action}
  \centering
  \begin{tabular}{lcc}
    \toprule
    VLA action & Position feedback & Success (\%) $\uparrow$ \\
    \midrule
    Latent token & $\times$ & $35.0\pm2.2$ \\
    Five-point target & 5\,Hz & $91.7\pm0.5$ \\
    Five-point target & 10\,Hz & $97.3\pm1.7$ \\
    Five-point target & 25\,Hz & $98.7\pm0.5$ \\
    Five-point target & 50\,Hz & $\mathbf{99.3\pm0.5}$ \\
    \bottomrule
  \end{tabular}
\end{table}

\begin{figure}[t]
  \centering
  \includegraphics[width=\columnwidth]{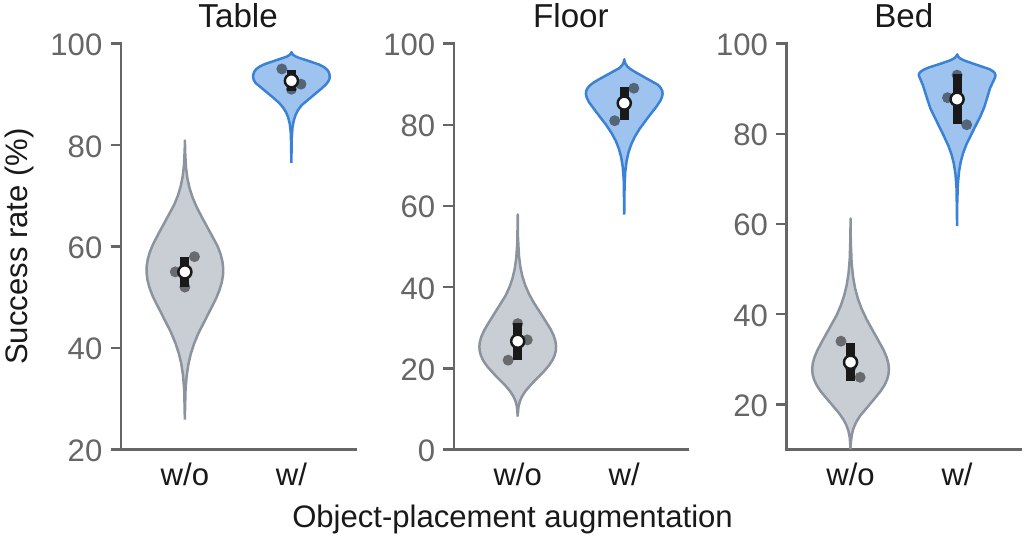}
  \caption{Effect of object-placement augmentation on closed-loop manipulation. Each colored dot represents 100 simulated episodes. The white dot and black bar show the mean and standard deviation across three runs.}
  \label{fig:vla_sim}
\end{figure}

\begin{figure*}[t]
  \centering
  \includegraphics[width=\textwidth]{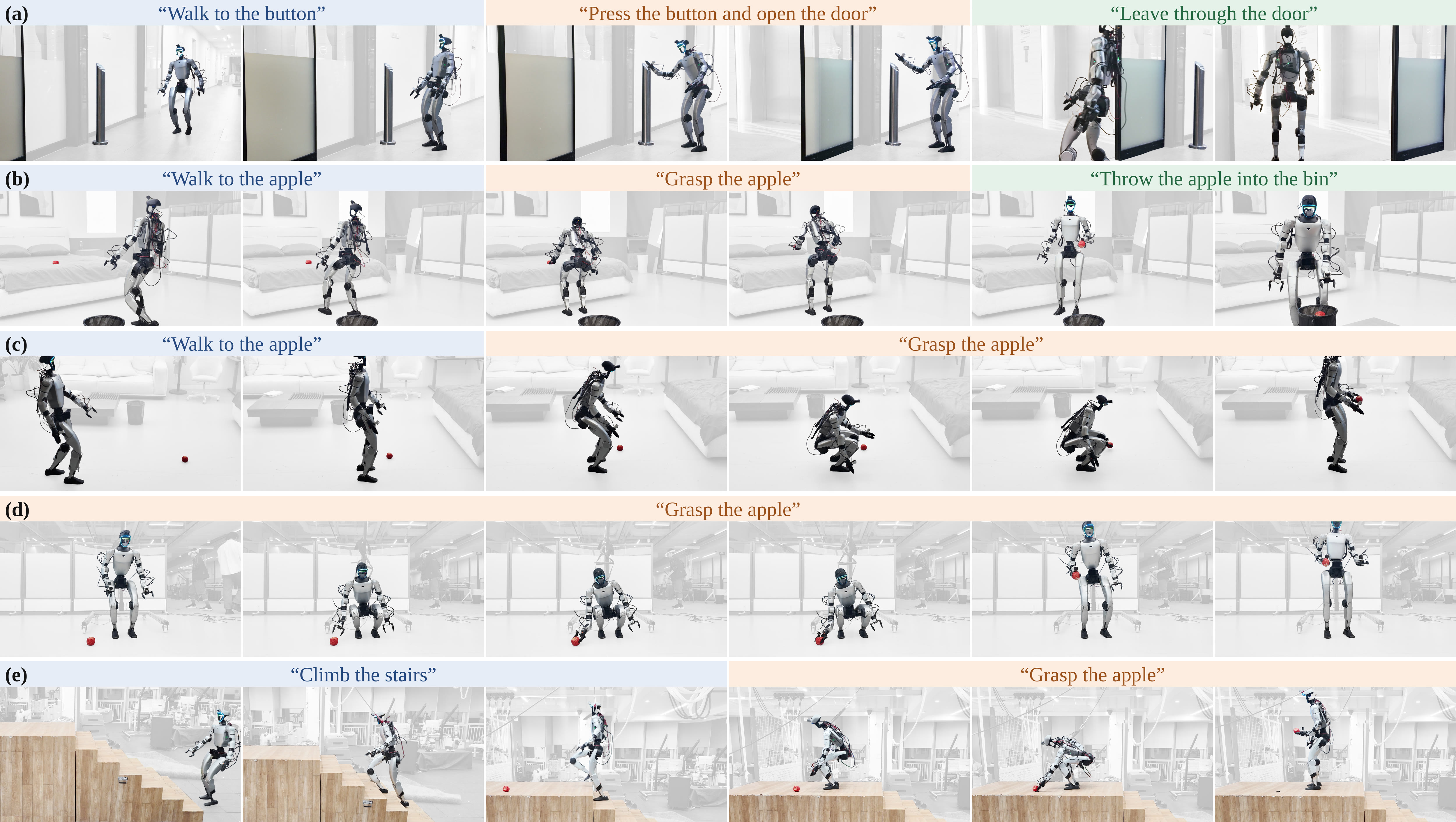}
  \caption{One VLA with the frozen tracker on a Unitree G1 (a) presses a button and walks through a sliding door, (b) throws an apple from a bed into a bin, (c, d) picks up an apple from the floor in two settings, and (e) climbs stairs and grasps an apple at the top. Each colored bar spans one instruction.}
  \label{fig:real}
\end{figure*}

\subsection{VLA Evaluation}
\label{sec:exp_vla}
We next examine how variation in object placement during data generation affects grasping. We then test whether a single VLA can combine stair climbing and grasping on the physical robot.

\subsubsection{Simulation}
We fine-tune two VLAs from the same $\pi_{0.5}$ weights using 1{,}200 rendered rollouts per model and the same frozen tracker. For the augmented dataset (Section~\ref{sec:rollout}), we execute each of 20 references at 20 object placements and render each execution under three appearances. For the baseline, we keep the object at its original placement in each reference.

We evaluate both models on three tasks (Fig.~\ref{fig:vla_sim}). The robot moves an object on a table to a target location, picks up an object from the floor, or picks up an object from a bed and drops it into a bin. We randomly displace the object by 10--30\,cm on the table, 10--20\,cm on the floor, and up to 1\,m along the bed. All displacements lie within the augmentation range. Success requires completing the task within 60\,s. We evaluate each trained model in three runs of 100 episodes per task.

Varying object placement during training improves mean success on all three tasks. Success rises from 55.0\% to 92.7\% on the table, from 26.7\% to 85.3\% on the floor, and from 29.3\% to 87.7\% on the bed. These results measure the downstream benefit of training on corrected demonstrations across placements. They do not isolate the contribution of each term in the correction law.

\subsubsection{Real robot}
We test whether a VLA fine-tuned entirely in simulation can climb stairs and grasp an object at the top on a Unitree G1. The VLA and tracker run on a laptop with an RTX~5080 GPU. The laptop communicates with the robot over Wi-Fi with a latency of about 120\,ms. Every 0.2\,s, the VLA uses head and wrist camera images, proprioception, and the current skill instruction to predict one second of targets and gripper commands. An Odin sensor provides odometry. We use no real-robot demonstrations for fine-tuning.

We use the same VLA checkpoint and tracker for all four tasks (Fig.~\ref{fig:real}). An operator issues one instruction per skill. For example, the operator first instructs the robot to climb the stairs and then asks it to grasp the object on the landing. The VLA controls both skills, while the operator selects when to switch instructions. In the three flat-ground tasks, it presses a button and walks through the sliding door, picks up an apple from a bed and throws it into a bin, or retrieves an apple from the floor. We test floor pickup in both a living room and a lab.

The robot completes two of three stair-climbing and grasping trials and all three trials of each flat-ground task.

\section{Conclusion}
\label{sec:conclusion}

We presented POINSOT, a framework for fine-tuning humanoid
VLAs entirely in simulation for loco-manipulation beyond
flat ground. A shared five-point representation allows us
to adapt reference motions to different object placements
during data generation and preserve closed-loop position
tracking during deployment. Our experiments show that
updating position feedback between VLA predictions improves
stair traversal. On a Unitree G1, a single VLA fine-tuned
on simulated demonstrations climbed stairs and grasped
an object at the top, demonstrating the feasibility of
combining locomotion and manipulation on uneven terrain
without teleoperated demonstrations. The current
system relies on external odometry and human instructions
for skill transitions. Future work will investigate onboard
state estimation, autonomous skill sequencing, and
reinforcement learning in simulation to further improve
task success.

\bibliographystyle{IEEEtran}
\bibliography{poinsot}

\end{document}